\documentclass[conference]{IEEEtran}
\IEEEoverridecommandlockouts

\usepackage{cite}
\usepackage{amsmath,amssymb,amsfonts}
\usepackage{algorithm}
\usepackage{algorithmic}
\usepackage{graphicx}
\usepackage{textcomp}
\usepackage{xcolor}
\def\BibTeX{{\rm B\kern-.05em{\sc i\kern-.025em b}\kern-.08em
    T\kern-.1667em\lower.7ex\hbox{E}\kern-.125emX}}
\usepackage{booktabs}
\usepackage{url}
\usepackage{tikz}
\usetikzlibrary{arrows.meta,positioning,fit,backgrounds,calc}
\definecolor{nSand}{HTML}{EFE6D2}
\definecolor{nSlate}{HTML}{D9E2E8}
\definecolor{nSlateD}{HTML}{BFCFDA}
\definecolor{nClay}{HTML}{F0D9C6}
\definecolor{nSage}{HTML}{D8E3CF}
\definecolor{nSageD}{HTML}{BCD2AE}
\definecolor{nStone}{HTML}{ECEAE5}
\definecolor{nSlateLine}{HTML}{5F7F96}
\definecolor{nClayLine}{HTML}{B27A55}
\definecolor{nSageLine}{HTML}{6E8F5F}
\definecolor{nSlateBg}{HTML}{F1F4F6}
\definecolor{nClayBg}{HTML}{FAF2EB}
\definecolor{nSageBg}{HTML}{F2F6EE}
\definecolor{nInk}{HTML}{3A3F44}

\begin{document}

\title{Multilingual Financial Embeddings via Multi-Stage Ensemble Distillation: A Controlled Study}

\author{
\IEEEauthorblockN{Farizeh Aldabbas\IEEEauthorrefmark{1}\IEEEauthorrefmark{2}\IEEEauthorrefmark{3},
Tobias Deu{\ss}er\IEEEauthorrefmark{1}\IEEEauthorrefmark{3},
Hossam Elsafty\IEEEauthorrefmark{1}\IEEEauthorrefmark{2}\IEEEauthorrefmark{3},
Rafet Sifa\IEEEauthorrefmark{1}\IEEEauthorrefmark{2}\IEEEauthorrefmark{3}}
\IEEEauthorblockA{
\IEEEauthorrefmark{1}University of Bonn, Bonn, Germany\\
\IEEEauthorrefmark{2}Fraunhofer IAIS, Sankt Augustin, Germany\\
\IEEEauthorrefmark{3}Lamarr Institute, Bonn, Germany}
}

\maketitle

\begin{abstract}
Adapting text embeddings to the financial domain often trades multilingual ability
for domain terminology. We study a three-stage distillation pipeline on a
trilingual Arabic, German, and English regulatory corpus: contrastive fine-tuning
(Stage~I), distillation from LLM relevance preferences (Stage~II), and ensemble distillation
of both into one 278M student (Stage~III). Our findings are mixed. First, the non-adapted
mE5-base encoder is hard to beat: it is stronger on most tasks, and distilling it alone into
a fresh student matches it. Second, aggressive contrastive fine-tuning damages the encoder,
and ensemble distillation recovers much of the loss (about 9 points on a four-task
average over the documented Stage~I recipe, stable across three seeds), with the
base-encoder member of the ensemble playing an important role. Third, a gentler Stage~I recipe and training-free weight
interpolation with the base encoder (WiSE-FT) recover most of the remaining loss, and
interpolating the distilled student slightly exceeds the base encoder on average (three seeds; the weight was not chosen on held-out data). The student is
as cheap to serve as mE5-base and encodes 1.9 times faster than BGE-M3, but it stays well
below mE5-base on multilingual retrieval, and stage-order ablations are inconclusive.
\end{abstract}


\section{Introduction}

Dense text embeddings are a core component of modern information access systems.
They support semantic retrieval, clustering, and retrieval-augmented generation
(RAG). By mapping queries and documents into one vector space, they go beyond
sparse lexical matching \cite{reimers2019sentence,karpukhin2020dense}.
Contrastive learning is now the dominant way to train them. Systems such as E5
and BGE combine contrastive objectives with large weakly supervised corpora and
give strong general-purpose embeddings \cite{wang2022text,xiao2023bge}.

General-purpose embeddings often struggle in specialized domains. Financial text
is a clear example. Regulatory reports, policy documents, and supervisory
guidance use formal language and domain-specific concepts that open-domain
corpora underrepresent. Even strong multilingual models can underperform on
finance tasks \cite{tang2025finmteb}.

Multilingual settings add a second problem. Multilingual models do well on
high-resource languages, but gaps remain once domain specialization is added
\cite{zhang2023miracl,tang2025finmteb}. Financial terminology in Arabic and
German is a typical case.

We study how domain-adapted and LLM-derived supervision combine in a compact
multilingual financial encoder. Our pipeline has three stages. Stage~I anchors
the encoder in financial semantics. Stage~II adds relevance preferences from an
LLM teacher. Stage~III compresses the teachers into one deployable student. We
do not propose a new architecture or a larger teacher. Instead, we ask when each
signal helps, how the signals complement each other, and whether the order in
which they are applied matters.

Our main contributions are:
\begin{itemize}
    \item We show that distilling a domain-adapted teacher, an LLM-preference
    teacher, and the base encoder into one student is repeatable across seeds (with
    the Stage~II-derived teacher fixed) and clearly improves over single-stage
    fine-tuning on classification and clustering tasks and on multilingual retrieval.
    \item We build a single 278M-parameter student that, like its non-adapted starting encoder,
    is competitive with baselines up to 25$\times$ larger on classification. It encodes
    faster and uses less memory than all four larger baselines, at a one-time
    training cost of about 16 GPU-hours for encoder training and distillation, excluding corpus construction and LLM teacher scoring.
    \item We give ablations on stage order and teacher composition, a matched comparison
    with identical final compression, and a LoRA baseline. They show that Stage~I's value inside the ensemble depends on its recipe, that aggressive contrastive fine-tuning can
    degrade downstream transfer, and that order effects are not robust.
    \item We show that the loss from over-aggressive Stage~I fine-tuning is mostly
    recoverable by two cheap means: a gentler Stage~I teacher (Avg$_4$ 64.9 vs.\ 62.9,
    three seeds), and training-free weight interpolation with the base encoder, which
    at weight 0.25 matches the base encoder on the five-task average for all three Stage~I checkpoints we tried.
    \item We build a 171,838-record trilingual financial retrieval corpus from 1,400 public
    regulatory PDFs.
\end{itemize}

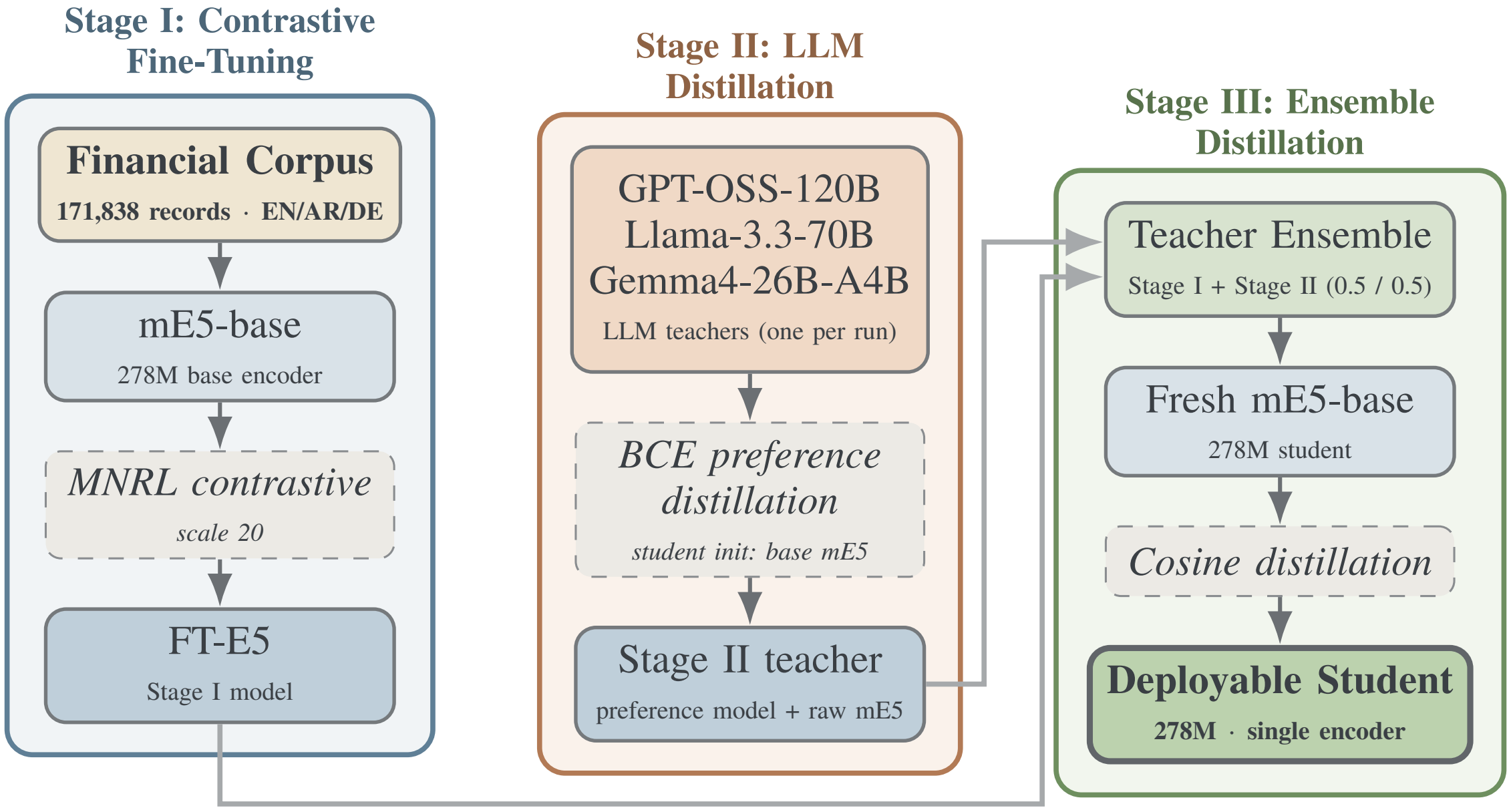
\begin{figure*}[t]
\centering
\resizebox{0.82\linewidth}{!}{%
\begin{tikzpicture}[
  node distance = 0.38cm and 1.2cm,
  W/.store in=\colW, W=2.4cm,
  corpus/.style = {draw, rounded corners=4pt, minimum width=\colW,
    minimum height=0.55cm, fill=nSand, draw=nInk!70, text=nInk, font=\footnotesize\bfseries, align=center, line width=0.7pt},
  enc/.style    = {draw, rounded corners=4pt, minimum width=\colW,
    minimum height=0.55cm, fill=nSlate, draw=nInk!70, text=nInk, font=\footnotesize, align=center, line width=0.7pt},
  tea/.style    = {draw, rounded corners=4pt, minimum width=\colW,
    minimum height=0.55cm, fill=nClay, draw=nInk!70, text=nInk, font=\footnotesize, align=center, line width=0.7pt},
  ens/.style    = {draw, rounded corners=4pt, minimum width=\colW,
    minimum height=0.55cm, fill=nSage, draw=nInk!70, text=nInk, font=\footnotesize, align=center, line width=0.7pt},
  lss/.style    = {draw, dashed, rounded corners=3pt, minimum width=\colW,
    minimum height=0.48cm, fill=nStone, draw=nInk!60, text=nInk, font=\footnotesize\itshape, align=center},
  outn/.style   = {draw, rounded corners=4pt, minimum width=\colW,
    minimum height=0.55cm, fill=nSlateD, draw=nInk!70, text=nInk, font=\footnotesize, align=center, line width=0.7pt},
  best/.style   = {draw, rounded corners=4pt, minimum width=\colW,
    minimum height=0.60cm, fill=nSageD, draw=nInk!80, text=nInk, font=\footnotesize\bfseries, align=center, line width=1.2pt},
  hdr/.style    = {inner sep=1pt, minimum width=\colW, font=\scriptsize\bfseries,
    align=center, text width=\colW},
  arr/.style    = {-Latex, thick, line width=0.8pt, color=nInk!75},
  xarr/.style   = {-Latex, thick, line width=1.0pt, color=nInk!45},
  stage1bg/.style = {draw=nSlateLine,  fill=nSlateBg,  rounded corners=5pt, line width=1.0pt},
  stage2bg/.style = {draw=nClayLine,fill=nClayBg, rounded corners=5pt, line width=1.0pt},
  stage3bg/.style = {draw=nSageLine, fill=nSageBg, rounded corners=5pt, line width=1.0pt},
]
\node[corpus] (dat)    {Financial Corpus\\{\tiny 171,838 records $\cdot$ EN/AR/DE}};
\node[enc,  below=0.33cm of dat]   (e5)     {mE5-base\\{\tiny 278M base encoder}};
\node[lss,  below=0.33cm of e5]   (lossI)  {MNRL contrastive\\{\tiny scale 20}};
\node[outn, below=0.33cm of lossI] (ftmod)  {FT-E5\\{\tiny Stage I model}};
\node[tea, right=1.2cm of e5, yshift=0.6cm, minimum height=1.55cm] (gpt) {GPT-OSS-120B\\Llama-3.3-70B\\Gemma4-26B-A4B\\{\tiny LLM teachers (one per run)}};
\node[lss, below=0.33cm of gpt]   (lossII) {BCE preference\\distillation\\{\tiny student init: base mE5}};
\node[outn, below=0.33cm of lossII] (distmod){Stage II teacher\\{\tiny preference model + raw mE5}};
\node[ens,  right=1.2cm of gpt] (ens)     {Teacher Ensemble\\{\tiny Stage I + Stage II (0.5 / 0.5)}};
\node[enc,  below=0.33cm of ens]     (student) {Fresh mE5-base\\{\tiny 278M student}};
\node[lss,  below=0.33cm of student] (lossIII) {Cosine distillation};
\node[best, below=0.33cm of lossIII] (bestmod) {Deployable Student\\{\tiny 278M $\cdot$ single encoder}};
\begin{scope}[on background layer]
  \node[stage1bg, fit=(dat)(ftmod), inner sep=6pt] (bg1) {};
  \node[stage2bg, fit=(gpt)(distmod), inner sep=6pt] (bg2) {};
  \node[stage3bg, fit=(ens)(bestmod), inner sep=6pt] (bg3) {};
\end{scope}
\node[hdr, text=nSlateLine!80!black, anchor=south] at ($(bg1.north)+(0,0.05cm)$) {\textbf{Stage I}: Contrastive Fine-Tuning};
\node[hdr, text=nClayLine!80!black, anchor=south] at ($(bg2.north)+(0,0.05cm)$) {\textbf{Stage II}: LLM Distillation};
\node[hdr, text=nSageLine!80!black, anchor=south] at ($(bg3.north)+(0,0.05cm)$) {\textbf{Stage III}: Ensemble Distillation};
\draw[arr] (dat) -- (e5); \draw[arr] (e5) -- (lossI); \draw[arr] (lossI) -- (ftmod);
\draw[arr] (gpt) -- (lossII); \draw[arr] (lossII) -- (distmod);
\draw[arr] (ens) -- (student); \draw[arr] (student) -- (lossIII);
\draw[arr] (lossIII) -- (bestmod);
\coordinate (gx1) at ($(distmod.east)+(0.4,0)$);
\coordinate (gx2) at ($(distmod.east)+(0.8,0)$);
\draw[xarr] (distmod.east) -- (gx1) |- ($(ens.west)+(0,0.12)$);
\draw[xarr] (ftmod.south) -- ++(0,-0.55) -| ($(gx2 |- ens.west)+(0,-0.12)$) -- ($(ens.west)+(0,-0.12)$);
\end{tikzpicture}%
}
\caption{Training pipeline. Stages~I and II are independent and both start from base
  encoders. Boxes inside a stage are inputs and losses, not steps in sequence.
  Stage~II uses one LLM teacher per run. Stage~III compresses a weighted ensemble of
  the Stage~I and Stage~II-derived models (gray arrows) into one fresh 278M student.}
\label{fig:pipeline}
\end{figure*}

\section{Related Work}
\label{sec:related}

\subsection{General Text Embeddings and Dense Retrieval}

E5 and BGE combine weakly
supervised contrastive pre-training with supervised fine-tuning. They score well
on the Massive Text Embedding Benchmark (MTEB), which covers classification,
clustering, retrieval, and semantic similarity
\cite{wang2022text,xiao2023bge,muennighoff2023mteb}. LLMs can also generate synthetic supervision for embedding
learning at scale \cite{wang-etal-2024-improving-text}. These pipelines
do not model regulatory financial text.

\subsection{Multilingual Embedding Models}

Multilingual models place equivalent text from different languages in one space
\cite{artetxe2019massively,feng2022language}. mE5 performs well on
multilingual retrieval benchmarks such as MIRACL
\cite{wang2024multilinguale5textembeddings,zhang2023miracl}. M3-Embedding adds
support for several retrieval paradigms (dense, sparse, multi-vector) and
granularities \cite{xiao2024m3}. Qwen3-Embedding \cite{zhang2025qwen3embedding} extends this with large-scale
instruction tuning. Even so, specialized domains remain hard, because pre-training data is mostly web text.

\subsection{Domain-Specific Financial Embeddings}

FinMTEB is a benchmark that exposes systematic weaknesses of general-purpose
models on financial tasks, including contract classification, sentiment
analysis, and regulatory retrieval \cite{tang2025finmteb}. LLM-based relevance
supervision gives large retrieval gains for financial bi-encoders over standard
fine-tuning \cite{brenner2025adaptation}. Most prior work is English-only and
uses single-stage fine-tuning. We build a trilingual
corpus (Arabic, German, English) and train in three stages.

\subsection{Knowledge Distillation and Ensemble Supervision}

Knowledge distillation transfers knowledge from large teachers to compact
students \cite{hinton2015distilling,sanh2019distilbert,gou2021knowledge}. In dense retrieval, distilling stronger rankers such as cross-encoders and ColBERT
\cite{khattab2020colbert} into bi-encoders improves small dense retrievers
\cite{hofstatter2021efficiently}. M3-Embedding
transfers knowledge from an ensemble across retrieval paradigms
\cite{xiao2024m3}. MultiProp shows that transfer from several teacher modalities
improves multilingual robustness \cite{aldabbas-etal-2025-multiprop}.
Born-again networks show that a student of the same size can outperform its
teacher \cite{furlanello2018bornagain}. We differ by comparing teacher compositions and, secondarily, the order in which the
supervision signals are applied.

\section{Methodology}
\label{sec:methodology}

\subsection{Overview}

Figure~\ref{fig:pipeline} shows the pipeline. Each column is one stage. Inside a
stage, boxes are inputs, losses, and the resulting model, and the arrows inside
a stage show data flow, not a sequence of trained models. Stage~I fine-tunes the
base encoder, mE5-base. In Stage~II, the three LLMs
are alternative teachers, and each run uses exactly one of them. Stage~I and
Stage~II do not depend on each other. Gray arrows mark the outputs that become Stage~III teachers.

\subsection{Problem Formulation}

Let $\mathcal{L} = \{\text{ar},\,\text{de},\,\text{en}\}$ and let $\mathcal{D}$
be a corpus of financial documents. We learn one encoder
$f_\theta : \mathcal{T} \rightarrow \mathbb{R}^d$ that maps text in any
$\ell \in \mathcal{L}$ to an $\ell_2$-normalized embedding. It should meet three
requirements.
(1)~\textbf{Domain fidelity:}
$\cos(f_\theta(q), f_\theta(p^+)) > \cos(f_\theta(q), f_\theta(p^-))$ for
financial query--passage pairs.
(2)~\textbf{Multilingual retrieval:} the encoder should retrieve well within and across the languages of $\mathcal{L}$,
evaluated with MLQARetrieval (Table~\ref{tab:mlqa}) on monolingual subsets and
five cross-language pairs.
(3)~\textbf{Deployment efficiency:} one encoder at constant inference cost.

Ensembles satisfy (1) and (2) but not (3), so we distill all signals into one compact student.

\subsection{Design Rationale}

Single-stage fine-tuning risks catastrophic forgetting and gives only pairwise
signal, and ensembles multiply inference cost. Stage~I adapts the encoder to the domain with MNRL, Stage~II adds relevance
structure from an LLM teacher, and Stage~III compresses a weighted ensemble of Stage~I and
Stage~II-derived teachers into one fresh 278M student. Stage~I and Stage~II are independent: both start from the base encoder and
meet only in Stage~III. The pipeline
therefore tests the \emph{composition} of the supervision, meaning which teachers
the student sees. Order is a secondary question. We test it in exploratory
ablations that apply the stages in a different order or leave one out
(Section~\ref{sec:results}).

\subsection{Stage I: Domain-Specific Contrastive Fine-Tuning}

We adapt \textbf{mE5-base} with Multiple Negatives Ranking
Loss (MNRL) and in-batch negatives. Most of the 171,838 corpus records have two positives, the aligned passage in two
of the three languages. A few have one
(1,369 records) or three (2,344 records). This gives 344,651 query--passage pairs. Training uses the \texttt{query} field of
each record (English in about 81\% of records). The query's translations into the other languages are not used. The loss is
\[
\mathcal{L}_{\text{MNRL}} = - \frac{1}{B} \sum_{i=1}^{B}
\log \frac{\exp(\text{sim}(q_i, p_i^+)/\tau)}
{\sum_{j=1}^{B} \exp(\text{sim}(q_i, p_j^+)/\tau)}
\]
where $\text{sim}(\cdot)$ is cosine similarity, $\tau$ is the temperature, and
$B$ is the batch size. We use scale $1/\tau = 20$, batch size 64, learning rate
$5\times10^{-5}$, three epochs, and linear decay.

\subsection{Stage II: Distillation from Large Teacher Models}

We distill from instruction-tuned LLM teachers \cite{hinton2015distilling}. Each Stage~II model uses the
scores of one teacher (GPT-OSS-120B, Llama-3.3-70B, or Gemma4-26B-A4B) and
starts from the base mE5 encoder on all 171,838 records. For each triplet $(q, p, n)$, the
teacher scores the positive and the negative on a 0--10 scale, rescaled to
$[0,1]$.
The score gap becomes a soft preference target:
\[
y_t = \sigma\!\left(\frac{s_t(q,p) - s_t(q,n)}{\tau_t}\right).
\]
The student is trained with
\begin{align}
\Delta_s &= \frac{\cos(e_s(q),e_s(p)) - \cos(e_s(q),e_s(n))}{\tau_s}, \nonumber\\
\mathcal{L}_{\text{distill}} &= \mathrm{BCEWithLogits}(\Delta_s,\; y_t).
\end{align}
We prefer BCE over KL divergence. BCE works directly on the pairwise margin and
needs no softmax over many negatives, which suits triplet data with one positive
and one negative per query. Training uses 3 epochs, batch size 32, learning rate
$2\times10^{-5}$, $\tau_t = \tau_s = 0.7$, and linear warmup over the first 10\%
of steps.

\subsection{Stage III: Ensemble-Based Knowledge Distillation}

The Stage~III student is a fresh mE5-base encoder. Its target is a weighted
ensemble of teacher embeddings:
\[
e_{\text{ensemble}} =
\frac{\sum_{k=1}^{K} w_k \, e_t^{(k)}}
{\left\lVert \sum_{k=1}^{K} w_k \, e_t^{(k)} \right\rVert_2}
\]
For our main model (ED-PlusLlama), the teachers are the Stage~I model and a
Stage~II-derived model, each with weight 0.5. The Stage~II-derived teacher is
itself distilled from the Llama-preference model together with raw mE5
(weights 1.0 and 0.5). Both teachers are 768-dimensional encoders fine-tuned from mE5-base, so we average
their embeddings directly, with no projection. The two spaces are similar but not
identical: for the original models on 3,000 queries, the mean cosine between the two
teachers' embeddings of the same query is 0.60 (linear CKA 0.58), each teacher has
cosine 0.89 with the normalized average, and the student reaches 0.99 with it.
The student minimizes a cosine and mean-squared-error objective:
\[
\mathcal{L}_{\text{ens}} = \lambda_{\cos}\left(1 - \cos(\hat{e}, e_{\text{ensemble}})\right)
+ \lambda_{\text{mse}} \tfrac{1}{d}\left\lVert \hat{e} - e_{\text{ensemble}} \right\rVert_2^2,
\]
with $\lambda_{\cos} = 0.7$ and $\lambda_{\text{mse}} = 0.3$. The student ends in an
$\ell_2$ normalization and the ensemble target is normalized, so both are unit
vectors. For unit vectors, $\tfrac{1}{d}\lVert\hat{e}-e\rVert_2^2 = \tfrac{2}{d}(1-\cos)$.
With $d=768$, the MSE term is therefore a rescaled copy of the cosine term and
adds about 0.1\% to it. In effect, Stage~III is a cosine distillation loss. We
keep the MSE term because it is part of the implementation. ED-PlusLlama and the ablation students use the first 150,000 queries, and
ED-Llama+E5 uses all 171,838. In Stage~III the student never sees passages: it
matches the ensemble embedding of each query. All use 3 epochs, batch size 32, learning rate
$10^{-5}$, and 10\% warmup.

\subsection{Overall Procedure}

Algorithm~\ref{alg:pipeline} gives the procedure for ED-PlusLlama. Other ensemble variants
change only the teacher set and weights in Stage~III.

\begin{algorithm}[!t]
\caption{Training procedure for ED-PlusLlama}
\label{alg:pipeline}
\small
\begin{algorithmic}[1]
\REQUIRE Corpus $\mathcal{D}$ of records $(q,\mathcal{P},\mathcal{N})$; base encoder $\theta_0$; Llama teacher $T$
\ENSURE Deployable encoder $\theta_{\mathrm{III}}$
\STATE \textbf{Stage I (domain anchoring)}
\STATE $\theta_{\mathrm{I}} \leftarrow \textsc{TrainMNRL}\big(\theta_0,\ \{(q,p) : p\in\mathcal{P}\}\big)$
\STATE \textbf{Stage II (preference distillation)}
\STATE $y(q,p,n) \leftarrow \sigma\big((s_T(q,p)-s_T(q,n))/\tau_t\big)$ for each positive $p$ and four negatives $n$
\STATE $\theta_{\mathrm{II}} \leftarrow \textsc{TrainBCE}\big(\theta_0,\ \{(q,p,n,y)\}\big)$
\STATE $\theta_{\mathrm{II}}^{*} \leftarrow \textsc{Distill}\big(\theta_0,\ \text{teachers } \theta_{\mathrm{II}}\,(1.0),\ \theta_0\,(0.5)\big)$
\STATE \textbf{Stage III (ensemble distillation)}
\STATE $e(x) \leftarrow \mathrm{norm}\big(0.5\,f_{\theta_{\mathrm{I}}}(x) + 0.5\,f_{\theta_{\mathrm{II}}^{*}}(x)\big)$ for the first 150,000 queries $x$
\STATE $\theta_{\mathrm{III}} \leftarrow \textsc{TrainCosine}\big(\theta_0,\ \{(x,e(x))\}\big)$
\RETURN $\theta_{\mathrm{III}}$
\end{algorithmic}
\end{algorithm}

\subsection{Design Choices}

The choices below are motivated, not optimized.

\emph{Three stages, MNRL, teachers, student.} Each stage supplies a different signal:
in-batch contrastive structure (Stage~I, the standard MNRL objective for E5- and BGE-style encoders), LLM
relevance preferences (Stage~II, from open-weight GPT-OSS-120B, Llama-3.3-70B, and Gemma4-26B-A4B that we could serve ourselves), and
compression into one encoder (Stage~III). The student, mE5-base (278M parameters), covers Arabic, German, and English. We did not test other numbers of stages, teachers, or student sizes.

\emph{Ensemble weights.} The main model uses fixed weights of 0.5 and 0.5. For
the Llama and raw-mE5 teacher, we trained three weightings (50/50, 67/33, and
80/20) and report the 67/33 variant (weights 1.0 and 0.5). All three were evaluated on the classification tasks, so this choice was not made on a
separate selection split. The reported 67/33 variant was not the highest scoring on
Avg$_4$ (50/50: 63.6; 67/33: 62.3; 80/20: 61.4).

\section{Training Data Construction}
\label{sec:data}

We build supervision from \textbf{1,400 publicly available PDFs} issued by
central banks, supervisory authorities, and AML organizations. The corpus is generated
automatically. The pipeline has five steps.

\emph{1. Text extraction.} We parse each PDF page with a hybrid parser. Pages
without embedded images are read directly with pypdf. Pages that contain images
are rendered to JPEG and transcribed by a vision-language model
(Gemma-4-31B-IT, temperature 0.2), which handles Arabic and Latin scripts. We then filter by
language, remove extraction artifacts (table and OCR residue), and split the text
into passages at paragraph boundaries.

\emph{2. Multilingual alignment.} We translate each passage into the other two
languages with Google Translate. We keep only passages whose translations all
succeeded.

\emph{3. Initial pairs.} Each aligned passage becomes an initial query in its source language. Two of its
three language versions serve as positives, and other passages from the corpus serve
as negatives.

\emph{4. Query refinement and scoring.} The same Gemma-4-31B-IT model rewrites
each query to be more specific and to use financial terminology, then scores the
example from 0 to 10 for the relevance of the positives, the irrelevance of the
negatives, and noise. We discard records scoring below 6. The rewritten query is translated into the other languages (Google Translate, with NLLB-200 as a fallback).

\emph{5. Hard negatives and cleaning.} Negatives are sampled from the corpus and filtered by cosine similarity under an
off-the-shelf embedding model, to keep challenging but irrelevant passages. We
remove positives shorter than 20 characters and anonymize personal e-mail
addresses and names.

The final corpus has \textbf{171,838} records. Each record has one query in
three languages, usually two positives (98\% of records), and usually four negatives (94\% of records).
A script- and keyword-based language detector labels the query as English in 81\% of
records, Arabic in 10\%, and German in 9\%. The two positives are Arabic and German
(47\% of records), Arabic and English (42\%), or German and English (8\%). About a
third of the records (35\%) therefore have a positive in the query's own language,
and nearly all (99.6\%) have one in another language. We train on all records in Stages~I and II (Stage~I uses 344,651
query--passage pairs and Stage~II about 1.36M triplets) and on the first 150,000 queries in Stage~III (all 171,838 for ED-Llama+E5). The first
150,000 records have a similar language mix (English 82\%, Arabic 11\%, German 7\%). We hold out nothing from this corpus, and all reported
results come from external MTEB benchmarks.

\section{Experimental Setup}
\label{sec:setup}

\subsection{Training Setup}

All experiments use PyTorch with Sentence-Transformers and HuggingFace
Transformers on NVIDIA V100 GPUs (32\,GB). The maximum sequence length is 512.
Table~\ref{tab:config} lists the settings of each stage.

\begin{table}[!t]
\centering
\small
\setlength{\tabcolsep}{4pt}
\resizebox{\columnwidth}{!}{%
\begin{tabular}{llll}
\toprule
 & \textbf{Stage~I} & \textbf{Stage~II} & \textbf{Stage~III} \\
\midrule
Signal   & in-batch negatives & teacher preference & ensemble embedding \\
Loss     & MNRL & BCE (soft labels) & cosine (+ tiny MSE) \\
Teachers & -- & 1 LLM scorer per run & Stage~I/II-derived models \\
Temp.    & scale 20 & $\tau_t{=}\tau_s{=}0.7$ & -- \\
Weights  & -- & -- & $\lambda_{\cos}{=}0.7$, $\lambda_{\text{mse}}{=}0.3$ \\
Batch / LR & 64 / $5{\times}10^{-5}$ & 32 / $2{\times}10^{-5}$ & 32 / $10^{-5}$ \\
Student  & mE5-base & from base mE5 & fresh mE5-base \\
\bottomrule
\end{tabular}%
}
\vspace{4pt}
\caption{Per-stage training configuration. Stage~I uses no warmup; Stages~II and
III use 10\% warmup. All stages use sequence length 512.}
\label{tab:config}
\end{table}

\subsection{Models Compared}

Table~\ref{tab:models} lists every model variant with its initialization,
teachers, and data. The prefix \textbf{FT} marks Stage~I models, \textbf{SD}
Stage~II models, and \textbf{ED} models from ensemble distillation (Stage~III).
In an ablation name such as S-II$\to$I, the S stands for \emph{Stage}, and the
arrow gives the order of the stages. Each ablation answers one question.
\emph{S-II$\to$I (reversed)} asks whether applying the signals in the opposite
order helps. \emph{S-I$\to$III (skip~II)} asks whether the LLM preference signal
adds anything beyond ensemble compression. \emph{LoRA-E5} asks whether a
parameter-efficient method on the same data matches full fine-tuning. FT-E5 and
ED-PlusLlama in the classification results are the seed-trained models. The original
Stage~I checkpoint could not be reproduced with the documented recipe (Avg$_4$ 59.4 vs.\ 53.7, see Limitations), so it is never
pooled with them and is used only where a row or caption says so. The gentle Stage~I variant
uses learning rate $10^{-5}$ for one epoch. ED-Llama+E5 is both a reported model
and the Stage~II-derived teacher of ED-PlusLlama.

\begin{table*}[t]
\centering
\small
\setlength{\tabcolsep}{4pt}
\begin{tabular}{llll}
\toprule
\textbf{Model} & \textbf{Initialization} & \textbf{Teachers (weight)} & \textbf{Data and loss} \\
\midrule
FT-E5 (Stage~I) & mE5-base & -- & 344,651 pairs, MNRL \\
SD-Llama (Stage~II only) & mE5-base & Llama-3.3-70B scores & 171,838 records, BCE \\
ED-Llama+E5 (Stage~III) & fresh mE5-base & SD-Llama (1.0), raw mE5 (0.5) & 171,838 queries, cosine \\
ED-PlusLlama (Stage~III) & fresh mE5-base & FT-E5 (0.5), ED-Llama+E5 (0.5) & 150,000 queries, cosine \\
S-I$\to$III (skip~II) & fresh mE5-base & FT-E5 (0.5), raw mE5 (0.5) & 150,000 queries, cosine \\
S-II$\to$I (reversed) & SD-Llama & -- & 301,231 pairs, MNRL \\
LoRA-E5 & mE5-base & -- & MNRL, rank-16 LoRA, merged \\
\midrule
FT-E5, gentle & mE5-base & -- & 344,651 pairs, MNRL, lr $10^{-5}$, 1 epoch \\
SD-Gemma4 (Stage~II only) & mE5-base & Gemma4-26B-A4B scores & 171,838 records, BCE \\
I$\to$II (Gemma4) & FT-E5, original & Gemma4-26B-A4B scores & 171,838 records, BCE \\
II$\to$I (Gemma4) & SD-Gemma4 & -- & 344,651 pairs, MNRL (documented recipe) \\
Matched students (Table~\ref{tab:matched}) & fresh mE5-base & five teacher sets (0.5 each, or 1.0 for one) & 150,000 queries, cosine \\
Distillation control & fresh mE5-base & raw mE5 (1.0) & 150,000 queries, cosine \\
ED-PlusLlama, gentle teacher & fresh mE5-base & FT-E5 gentle (0.5), ED-Llama+E5 (0.5) & 150,000 queries, cosine \\
WiSE-FT interpolation & -- & -- & $\alpha\,\theta_{\mathrm{FT}}+(1-\alpha)\,\theta_{\mathrm{mE5}}$, no training \\
\bottomrule
\end{tabular}
\caption{Model variants (all mE5-base based, 278M parameters). ``Fresh'': the student starts from the base encoder, not from a teacher. Matched students: the teacher pairs of Table~\ref{tab:matched}.}
\label{tab:models}
\end{table*}

\subsection{Evaluation Protocol}

We evaluate with MTEB \cite{muennighoff2023mteb}. We do not fine-tune the encoder
on any evaluation task. Classification tasks use the MTEB protocol: a logistic
regression is trained on the frozen embeddings with 8 examples per label drawn
from the task's training split, repeated for 10 experiments, and accuracy is
averaged over experiments. We therefore describe the setting as \emph{frozen
encoder with a few-shot linear probe}, not zero-shot. MTEB encodes texts without
E5's \texttt{query:} and \texttt{passage:} prefixes. Stages~I and II were trained with the prefixes. The distillation of ED-Llama+E5
encoded queries with the \texttt{query:} prefix and that of ED-PlusLlama did not. On Banking77, adding the
\texttt{query:} prefix at test time changes the score by less than one point for
every model we checked (the non-adapted encoder, the original and re-run Stage~I,
the gentle Stage~I, and ED-PlusLlama), so we report results without prefixes. On MLQARetrieval, adding both prefixes changes nDCG@10 by at most 1.3 points for mE5-base, the documented Stage~I recipe, and ED-PlusLlama (one seed), and lowers the original Stage~I checkpoint by 3 points, without changing the ranking of these models. Qwen3-Embedding and E5-Mistral are evaluated with their
task instructions in Table~\ref{tab:main}, and without them in the other tables and in the efficiency measurements.

We use eight MTEB tasks. Three are finance- or law-related English tasks: Banking77
(banking customer queries), FinancialPhrasebank (financial news sentiment), and MAUD
(merger agreements). Headline is a Russian news-headline task, so it tests transfer to a
language absent from our corpus. AmazonCounterfactual, Tweet Sentiment, and Reddit
Clustering are general-domain English tasks that complete our averages, and MLQARetrieval
tests multilingual retrieval. We exclude other genres such as general summarization.
Classification uses accuracy, clustering uses V-measure, and retrieval uses
nDCG@10.

Where MTEB offers versions or subsets, we use the v2 tasks for FinancialPhrasebank,
Headline, and MAUD, the English-extended subset (en-ext) of AmazonCounterfactual,
and the monolingual Arabic, German, and English subsets of MLQARetrieval (plus
five cross-language pairs for the cross-language results). All comparisons use
standard MTEB splits.

We report representative models from each stage, baselines from 568M to 7B
parameters from the E5, BGE, and Qwen3 families, and the non-adapted mE5-base
encoder, which is the starting point of every model we train.

\section{Results}
\label{sec:results}

This section reports five results: a stage-wise ladder over a four-task average,
the comparison with larger baselines on classification tasks, ablations on order and
composition, multilingual retrieval, and cost and efficiency. Unless noted,
numbers for our models are means over three training seeds.

\subsection{Stage-Wise Ladder}

\begin{table}[!t]
\centering
\small
\setlength{\tabcolsep}{4pt}
\resizebox{\linewidth}{!}{%
\begin{tabular}{lcccccc}
\toprule
\textbf{Model} & \textbf{Runs} & \textbf{B77} & \textbf{AmzCF} & \textbf{Tweet} & \textbf{Reddit} & \textbf{Avg$_4$} \\
\midrule
\multicolumn{7}{l}{\textit{References and single models}} \\
mE5-base, not adapted (start)        & -- & 74.1 & 78.7 & 61.3 & 45.7 & 65.0 \\
Distill mE5-base alone (control)     & 3 & 74.3 & 78.2 & 61.8 & \textbf{47.1} & \textbf{65.3} $\pm$ 0.0 \\
Stage~I, documented recipe (FT-E5)   & 3 & 66.0 & 74.8 & 58.1 & 16.1 & 53.7 $\pm$ 0.4 \\
Stage~I, gentle (lr $10^{-5}$, 1 ep.) & 3 & 73.6 & \textbf{79.7} & 62.6 & 25.3 & 60.3 $\pm$ 0.0 \\
Stage~I, original checkpoint         & 1 & 72.4 & 79.2 & 61.3 & 24.8 & 59.4 \\
Stage~II alone, Llama teacher        & 1 & 72.7 & 70.3 & 57.9 & 31.1 & 58.0 \\
Stage~I then II, Gemma4 (sequential)  & 1 & 65.7 & 70.0 & 58.5 & 18.2 & 53.1 \\
Stage~II alone, Gemma4 teacher       & 3 & 65.9 & 70.2 & 58.5 & 17.0 & 52.9 $\pm$ 0.1 \\
S-II$\to$I (reversed, sequential)    & 3 & 68.7 & 75.1 & 58.5 & 15.7 & 54.5 $\pm$ 0.9 \\
Stage~II then I, Gemma4 (sequential) & 1 & 64.5 & 71.7 & 58.1 & 13.1 & 51.9 \\
\midrule
\multicolumn{7}{l}{\textit{Ensemble distillation (Stage~III)}} \\
S-I$\to$III (skip~II)                & 3 & 72.2 & 77.6 & 61.7 & 29.6 & 60.3 $\pm$ 0.1 \\

ED-Llama+E5 (no Stage~I), 67/33     & 1 & 75.7 & 73.4 & 60.9 & 39.2 & 62.3 \\
ED-Llama+E5, weights 50/50           & 1 & 76.1 & 74.5 & 61.7 & 42.0 & 63.6 \\
ED-Llama+E5, weights 80/20           & 1 & 75.3 & 72.6 & 60.3 & 37.3 & 61.4 \\
ED-PlusLlama                         & 3 & 75.8 & 76.5 & 62.7 & 36.4 & 62.9 $\pm$ 0.1 \\
ED-PlusLlama, gentle Stage~I teacher & 3 & \textbf{77.2} & 78.2 & \textbf{63.7} & 40.5 & 64.9 $\pm$ 0.1 \\
\bottomrule
\end{tabular}%
}
\vspace{4pt}
\caption{Stage-wise comparison. The ED-Llama+E5 weights are SD-Llama/raw mE5. \textbf{Bold}: best per column. Avg$_4$: mean of B77, AmzCF, Tweet, and Reddit. Runs: training seeds ($\pm$: standard deviation of Avg$_4$). mE5-base is the starting encoder. ED-PlusLlama with the original Stage~I checkpoint: 64.6 (one run).}
\label{tab:ladder}
\end{table}

Table~\ref{tab:ladder} orders the variants on Avg$_4$. Four observations stand
out.

\textbf{Stage~I depends strongly on how it is trained.} The documented recipe
(3 epochs, learning rate $5\times10^{-5}$) lowers Avg$_4$ to 53.7 over three seeds.
A gentler recipe (1 epoch, $10^{-5}$) reaches 60.3. Our original Stage~I
checkpoint (59.4) is close to the gentle one. We could not reproduce it with the
documented recipe, so some detail of the original run is unrecorded.

\textbf{Single trained models vary widely.} Stage~II alone scores 58.0 with the Llama teacher (one run) and 52.9 $\pm$ 0.1 with
Gemma4 (three runs). Applying Stage~I before Stage~II with Gemma4 (53.1)
gives no gain over Stage~II alone (52.9).

\textbf{Ensemble distillation helps among fine-tuned models.} ED-PlusLlama reaches
62.9, at least 2.6 points above every single fine-tuned model, with a standard
deviation of 0.1 across seeds. Without Stage~I (ED-Llama+E5), the score is 62.3,
so with the documented Stage~I recipe, Stage~I adds only 0.6 points inside the ensemble.

\textbf{The starting encoder scores highest.} The non-adapted mE5-base reaches 65.0,
above every trained model except the control described below. The gap comes almost
entirely from Reddit Clustering: Stage~I lowers it from 45.7 to 16.1, and no other
trained model exceeds 40.5. On the other three tasks, the gentle Stage~I recipe
(72.1) and ED-PlusLlama (71.7) are slightly above mE5-base (71.4). A control that
distills mE5-base alone into a fresh student scores 65.3 (three seeds), so the
distillation step itself loses little on this average. Against this control, every
teacher fine-tuned on our corpus lowers Avg$_4$: by 2.4 points for ED-PlusLlama, 3.0
for ED-Llama+E5, and 5.0 for skip~II. Only Banking77 improves for both ensemble
students (+1.6 and +1.5).

\subsection{Classification Benchmarks: Comparison with Baselines}

\begin{table}[!t]
\centering
\small
\setlength{\tabcolsep}{2pt}
\resizebox{\columnwidth}{!}{%
\begin{tabular}{lrcccccc}
\toprule
\textbf{Model} & \textbf{Params} & \textbf{B77} & \textbf{FinPh} & \textbf{AmzCF} & \textbf{Head} & \textbf{MAUD} & \textbf{Avg$_5$} \\
\midrule
\multicolumn{8}{l}{\textit{Baselines}} \\
BGE-M3 & 568M & 81.9 & 80.1 & 76.2 & 69.2 & \textbf{45.6} & 70.6 \\
Qwen3-0.6B$^\ddagger$ & 596M & 80.7 & 71.1 & 93.9 & 81.6 & 43.6 & 74.2 \\
Qwen3-4B$^\ddagger$ & 4B & \textbf{86.2} & 65.4 & \textbf{95.4} & 84.4 & 42.7 & \textbf{74.8} \\
E5-Mistral$^\ddagger$ & 7B & 81.4 & 68.6 & 73.4 & \textbf{86.4} & 41.5 & 70.3 \\
\midrule
\multicolumn{8}{l}{\textit{References (278M)}} \\
mE5-base & 278M & 74.1 & 81.2 & 78.7 & 74.2 & 43.4 & 70.3 \\
mE5-base distilled alone & 278M & 74.3$\pm$0.1 & \textbf{81.6}$\pm$0.1 & 78.2$\pm$0.1 & 76.5$\pm$0.0 & 44.0$\pm$0.1 & 70.9$\pm$0.0 \\
\midrule
\multicolumn{8}{l}{\textit{Our models and ablations (278M)}} \\
FT-E5 (Stage~I) & 278M & 66.0$\pm$0.9 & 71.0$\pm$1.3 & 74.8$\pm$0.9 & 60.7$\pm$0.9 & 37.4$\pm$0.7 & 62.0$\pm$0.4 \\
FT-E5, original$^\dagger$ & 278M & 72.4 & 73.1 & 79.2 & 63.0 & 37.9 & 65.1 \\
FT-E5, gentle & 278M & 73.6$\pm$0.1 & 73.8$\pm$0.1 & \underline{79.7}$\pm$0.3 & 65.9$\pm$0.4 & 40.9$\pm$0.5 & 66.8$\pm$0.2 \\
SD-Llama (Stage~II only)$^\dagger$ & 278M & 72.7 & 70.9 & 70.3 & 70.4 & 33.4 & 63.5 \\
ED-Llama+E5 (III)$^\dagger$ & 278M & 75.7 & 75.9 & 73.4 & \underline{72.1} & \underline{43.5} & 68.1 \\
ED-PlusLlama (III) & 278M & 75.8$\pm$0.0 & 77.7$\pm$0.7 & 76.5$\pm$0.4 & 69.5$\pm$0.2 & 40.9$\pm$0.3 & 68.1$\pm$0.2 \\
ED-PlusLlama, orig.$^\dagger$ & 278M & \underline{77.2} & \underline{78.9} & 78.1 & 69.9 & 41.5 & \underline{69.1} \\
S-I$\to$III (skip~II) & 278M & 72.2$\pm$0.5 & 77.5$\pm$0.7 & 77.6$\pm$0.3 & 69.0$\pm$0.3 & 40.8$\pm$0.1 & 67.4$\pm$0.2 \\
S-II$\to$I (reversed) & 278M & 68.7$\pm$0.9 & 69.7$\pm$0.8 & 75.1$\pm$2.2 & 57.8$\pm$1.3 & 39.3$\pm$0.4 & 62.1$\pm$0.9 \\
LoRA-E5$^\dagger$ & 278M & 74.7 & 65.0 & 78.1 & 65.5 & 25.1 & 61.7 \\
\bottomrule
\end{tabular}%
}
\vspace{4pt}
\caption{Classification results. Our models: mean $\pm$ std over three seeds (rows with $\pm$), or $^\dagger$ a single run. \textbf{Bold}: best overall; \underline{underline}: best among our trained 278M models, single runs included. B77: Banking77; FinPh: FinancialPhrasebank (v2); AmzCF: AmazonCF; Head: Headline (Russian news); Avg$_5$: mean of the five tasks. ED-Llama+E5 weights were chosen on these tasks. $^\ddagger$Evaluated with their task instructions. Without instructions the same models score 69.1, 70.4, and 70.8 (Avg$_5$). We did not test why the Qwen3 models score higher.}
\label{tab:main}
\end{table}

Table~\ref{tab:main} compares our models with four larger baselines. Four points stand out.

\textbf{Close to larger models on classification tasks.} ED-PlusLlama has an Avg$_5$ of
68.1, 2.2 and 2.5 points below E5-Mistral-7B (70.3) and BGE-M3 (70.6), and 6.1 and 6.7 points
below the two Qwen3 models (74.2, 74.8) when these are run with their task instructions. The
baselines are 2 to 25 times larger. The Qwen3 lead comes mostly from AmazonCF and Headline; we did not investigate its cause. The non-adapted mE5-base already reaches 70.3,
so the student's closeness to BGE-M3 and E5-Mistral comes mainly from the backbone, and the student is 2.2 points below its
starting encoder. All four baselines remain better on Banking77. On Headline (Russian) and MAUD,
ED-Llama+E5 (one run) is close to the baselines (72.1 and 43.5), as is mE5-base (74.2
and 43.4).

\textbf{Clear gains over Stage~I.} ED-PlusLlama improves on Stage~I on all five
tasks, by 1.7 (AmazonCF) to 9.8 (Banking77) points. All gains exceed the seed standard deviations (at most 1.3). The smallest, on
AmazonCF, is about twice the larger of the two (0.9).

\textbf{Against the starting encoder.} The non-adapted mE5-base is a strong
reference. On the five tasks of Table~\ref{tab:main}, ED-PlusLlama is better on
Banking77 (+1.7) and lower on the other four, by 2.2 to 4.7 points. On the two
further tasks in Table~\ref{tab:ladder}, it is better on Tweet Sentiment (+1.4)
and much lower on Reddit Clustering ($-$9.3). The pipeline therefore recovers much
of what Stage~I loses, but improves on the starting encoder only on Banking77 and Tweet Sentiment. The control that distills mE5-base alone scores slightly above it (Avg$_5$ 70.9), so the gap to
the student comes from the corpus-trained teachers. The same holds on the three finance- and
law-related English tasks (Banking77, FinancialPhrasebank, MAUD): mE5-base averages 66.2, the
control 66.6, and ED-PlusLlama 64.8, so adaptation does not help on the finance tasks on average.

\textbf{A paired test.} A paired bootstrap (10,000 resamples of the test
examples, using MTEB's own per-example predictions) compares ED-PlusLlama with
Stage~I on Avg$_5$. For the seed-1 models, which we can reproduce, the difference
is 6.3 points with a 95\% CI of [5.9, 6.7]. For the original checkpoint and the
original ED-PlusLlama run it is 4.0 points with a CI of [3.7, 4.3]. These
intervals cover test-set sampling only, not training-seed variance.

\subsection{Order and Composition Ablations}

\begin{figure*}[!t]
\centering
\includegraphics[width=0.90\textwidth, height=4.7cm]{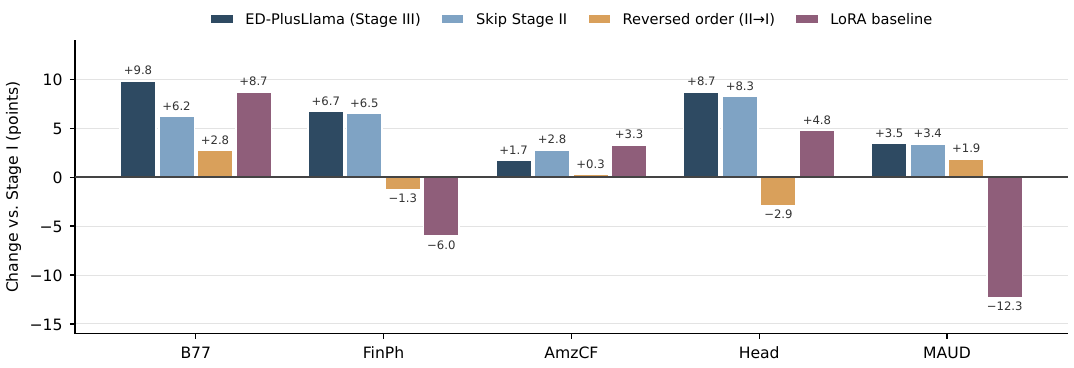}
\caption{Change relative to Stage~I (three-seed mean), in points. Standard deviations are in Table~\ref{tab:main}. Labels use unrounded means. LoRA is a single run. Abbreviations as in Table~\ref{tab:main}.}
\label{fig:deltas}
\end{figure*}

Figure~\ref{fig:deltas} shows the change relative to Stage~I (documented recipe,
mean of three seeds) for the ablation rows of Table~\ref{tab:main}. The standard
deviations over seeds are in that table. LoRA is a single run.

\emph{Full pipeline.} ED-PlusLlama gains on every task.

\emph{Skipped Stage~II.} Skipping Stage~II (S-I$\to$III) gives nearly the same
gains, except on Banking77 (+6.2 instead of +9.8). The LLM preference signal therefore matters mainly for Banking77 and for Reddit Clustering (36.4 vs.\ 29.6, Table~\ref{tab:ladder}). On AmazonCF, skipping it is slightly
better.

\emph{Reversed order (exploratory).} Applying Stage~II before Stage~I
(S-II$\to$I) gives small and mixed changes relative to Stage~I (from $-$2.9 on
Headline to $+$2.8 on Banking77). This run is not matched to Stage~I (see Limitations), so we do not attribute the result to order.

\emph{LoRA.} LoRA gains on Banking77 (+8.7), AmazonCF (+3.3), and Headline (+4.8) but collapses
on MAUD ($-$12.3) and FinPh ($-$6.0). Adapter-based fine-tuning on the same data does not
reproduce the pipeline's gains.

\textbf{Matched comparison.} The ablations above change more than order. To control
for this, we trained five Stage~III students with identical settings (Gemma4 as
the LLM). Only the teacher models differ, and each is a single run. The fifth distills the Stage~II model alone, without the raw encoder.
Table~\ref{tab:matched} shows the result. Using Stage~II plus the base encoder, with
no Stage~I at all, scores 61.5, the same as Stage~I and Stage~II together (61.4) or
Stage~I followed by Stage~II (61.4). In these single runs, Stage~I gives no
measurable advantage on this average, although we cannot conclude that its
contribution is exactly zero. Stage~I after Stage~II (row~4) is 1.9 points lower than
before it (row~2), almost all from Reddit Clustering (27.6 vs.\ 35.2), but row~2 uses
the original Stage~I checkpoint (5.7 Avg$_4$ points above the documented recipe of row~4),
so the gap may reflect the recipe. We do not treat it as a robust order effect.

\begin{table}[!t]
\centering
\small
\setlength{\tabcolsep}{3pt}
\resizebox{\columnwidth}{!}{%
\begin{tabular}{lcccccccc}
\toprule
\textbf{Teachers in Stage~III} & \textbf{Avg$_4$} & \textbf{B77} & \textbf{FinPh} & \textbf{AmzCF} & \textbf{Head} & \textbf{MAUD} & \textbf{Tweet} & \textbf{Reddit} \\
\midrule
Stage~I, Stage~II (independent) & 61.4 & \textbf{75.5} & 76.9 & \textbf{77.3} & 65.2 & 40.9 & \textbf{62.7} & 30.2 \\
Stage~I then Stage~II, raw mE5 & 61.4 & 74.5 & \textbf{79.4} & 73.4 & 68.4 & \textbf{44.1} & 62.6 & 35.2 \\
Stage~II, raw mE5 (no Stage~I)  & \textbf{61.5} & 74.7 & 78.2 & 73.6 & \textbf{68.9} & \textbf{44.1} & 61.9 & \textbf{35.9} \\
Stage~II then Stage~I, raw mE5  & 59.5 & 72.5 & 77.9 & 75.2 & 66.9 & 40.0 & 62.6 & 27.6 \\
Stage~II alone, no raw mE5 (both teachers) & 57.0 & 71.8 & 71.1 & 71.9 & 63.1 & 41.2 & 60.2 & 24.3 \\
\bottomrule
\end{tabular}%
}
\vspace{3pt}
\caption{Matched comparison (Gemma4 as the LLM, one run each). \textbf{Bold}: best per column; differences of about one point are within single-run noise. Same Stage~III recipe in every row (fresh mE5-base student, 150,000 queries, equal weights, cosine loss). Rows 1 and 2 use the original Stage~I checkpoint, row 4 the documented recipe. Avg$_4$ as in Table~\ref{tab:ladder}.}
\label{tab:matched}
\end{table}

\subsection{Interpolation and Teacher Quality}

Two cheap interventions address the Stage~I damage found above. First, we replace the
Stage~I teacher inside the full pipeline with the gentle checkpoint (ED-PlusLlama with
a gentle teacher; Stage~II teacher, data, and Stage~III recipe unchanged; three
seeds). Second, we interpolate the weights of a Stage~I checkpoint with the base
encoder, $\theta=\alpha\,\theta_{\mathrm{FT}}+(1-\alpha)\,\theta_{\mathrm{base}}$,
following WiSE-FT \cite{wortsman2022robust}. This needs no training. Table~\ref{tab:wise}
shows both.

\begin{table}[!t]
\centering
\small
\setlength{\tabcolsep}{3pt}
\resizebox{\columnwidth}{!}{%
\begin{tabular}{lccccccccc}
\toprule
\textbf{Model} & \textbf{Avg$_5$} & \textbf{Avg$_4$} & \textbf{B77} & \textbf{FinPh} & \textbf{AmzCF} & \textbf{Head} & \textbf{MAUD} & \textbf{Tweet} & \textbf{Reddit} \\
\midrule
mE5-base, not adapted & 70.3 & 65.0 & 74.1 & 81.2 & 78.7 & 74.2 & 43.4 & 61.3 & 45.7 \\
\midrule
Documented, $\alpha$=0.25 & 70.4 & 66.0 & 75.6 & 80.1 & 79.7 & 72.9 & 43.6 & 62.8 & 45.9 \\
Documented, $\alpha$=0.50 & 68.3 & 62.8 & 74.2 & 77.2 & 78.4 & 70.5 & 40.9 & 62.2 & 36.2 \\
Documented, $\alpha$=0.75 & 65.2 & 58.0 & 70.6 & 74.1 & 76.3 & 66.1 & 38.8 & 60.5 & 24.7 \\
Original$^\ast$, $\alpha$=0.25 & 70.6 & 65.4 & 74.9 & 81.2 & \textbf{80.0} & 72.7 & \textbf{44.1} & 62.3 & 44.4 \\
Original$^\ast$, $\alpha$=0.50 & 69.6 & 64.5 & 75.3 & 79.7 & 79.7 & 70.4 & 42.7 & 62.8 & 40.2 \\
Original$^\ast$, $\alpha$=0.75 & 67.6 & 62.0 & 74.6 & 77.3 & 79.5 & 66.7 & 39.7 & 62.3 & 31.5 \\
Gentle, $\alpha$=0.25 & 70.4 & 64.9 & 74.6 & 81.0 & 79.4 & 72.9 & 44.0 & 62.3 & 43.4 \\
Gentle, $\alpha$=0.50 & 69.8 & 64.0 & 74.9 & 79.6 & 79.7 & 70.9 & 44.0 & 63.1 & 38.5 \\
Gentle, $\alpha$=0.75 & 68.5 & 62.3 & 74.6 & 77.2 & 79.8 & 68.4 & 42.5 & 63.3 & 31.4 \\
\midrule
ED-PlusLlama, documented teacher & 68.1 & 62.9 & 75.8 & 77.7 & 76.5 & 69.5 & 40.9 & 62.7 & 36.4 \\
ED-PlusLlama, gentle teacher & 69.5 & 64.9 & \textbf{77.2} & 78.6 & 78.2 & 70.7 & 42.8 & \textbf{63.7} & 40.5 \\
\midrule
ED-PlusLlama, interpolated, $\alpha$=0.10 & 70.5 & 65.6 & 74.8 & 81.6 & 78.1 & \textbf{74.3} & 43.8 & 62.0 & 47.5 \\
ED-PlusLlama, interpolated, $\alpha$=0.25 & \textbf{70.7} & \textbf{66.3} & 75.7 & \textbf{81.7} & 77.7 & 74.2 & \textbf{44.1} & 62.8 & \textbf{48.9} \\
ED-PlusLlama, interpolated, $\alpha$=0.50 & 70.4 & 66.1 & 76.8 & 80.6 & 77.1 & 73.6 & 43.8 & 63.4 & 47.1 \\
\bottomrule
\end{tabular}%
}
\vspace{3pt}
\caption{Interpolation of Stage~I checkpoints with mE5-base (weight $\alpha$ on the fine-tuned model; one run each), ED-PlusLlama with two Stage~I teachers (three-seed means), and the three ED-PlusLlama seeds interpolated the same way (three-seed means). \textbf{Bold}: best per column. Avg$_5$: B77, FinPh, AmzCF, Head, MAUD. Avg$_4$ as in Table~\ref{tab:ladder}. $^\ast$Original checkpoint, not reproducible with the documented recipe.}
\label{tab:wise}
\end{table}

\emph{Gentle teacher.} With a gentle Stage~I teacher, ED-PlusLlama rises from 62.9 to
64.9 on Avg$_4$ (standard deviation 0.1 over seeds) and from 68.1 to 69.5 on Avg$_5$,
with gains on every task (Reddit Clustering 36.4 to 40.5). It also has the best
Banking77 (77.2) and Tweet Sentiment (63.7) in Table~\ref{tab:wise}, but it remains 0.1 below
mE5-base on Avg$_4$ and 0.8 below on Avg$_5$. The Stage~I recipe therefore matters
for the final student: about 2 points of Avg$_4$ are due to the recipe of the Stage~I teacher.

\emph{Interpolation.} At $\alpha=0.25$, all three Stage~I checkpoints reach 70.4 to
70.6 on Avg$_5$, against 70.3 for mE5-base, and 64.9 to 66.0 on Avg$_4$, against 65.0.
For the checkpoints alone this is a match, not a clear win: the fine-tuned checkpoints gain 1 to 2 points on
Banking77 and Tweet Sentiment and lose 1 to 2 points on Headline and, for the
documented checkpoint, FinPhrasebank. The documented checkpoint, the worst on its own
(53.7), profits most: interpolation lifts it by 12.3 Avg$_4$ points, and it ends up above the
full ED-PlusLlama pipeline (62.9) and the gentle-teacher variant (64.9) without any
distillation. Interpolating a distilled student is stronger: ED-PlusLlama with mE5-base at $\alpha=0.25$
reaches Avg$_4$ 66.3 and Avg$_5$ 70.7 (three seeds, standard deviation 0.1), above mE5-base (65.0, 70.3), mainly through Reddit Clustering (48.9 vs.\ 45.7), and 0.10
and 0.50 give 65.6 and 66.1 (weights not selected on held-out data). Larger weights
degrade steadily for the Stage~I checkpoints, and Reddit Clustering falls fastest (45.9 at $\alpha=0.25$ to 24.7 at
0.75 for the documented checkpoint). The best weight lies at the lowest value of our grid.
We also scored $\alpha$ from 0.10 to 0.50 on general-domain validation tasks that are not part of any reported average
(Emotion, ToxicConversations, IMDB). Their accuracy only falls as $\alpha$ grows (IMDB for the documented checkpoint: 85.1 at 0.10, 83.6 at 0.25, 74.1 at 0.50),
so these tasks always favour the smallest weight, and they cannot pick the domain trade-off. We have no in-domain validation set, so
$\alpha=0.25$ is a compromise between domain gain and forgetting, not an optimum.

\emph{Other checks.} Stage~I at scale 100 (54.7) and Stage~III on all three query translations (62.4) did not help (one run each).

\subsection{Multilingual Retrieval}

\begin{table}[!t]
\centering
\small
\setlength{\tabcolsep}{3pt}
\resizebox{\linewidth}{!}{%
\begin{tabular}{lrcccc}
\toprule
\textbf{Model} & \textbf{Params} & \textbf{AR} & \textbf{DE} & \textbf{EN} & \textbf{Cross} \\
\midrule
\multicolumn{6}{l}{\textit{Baselines}} \\
BGE-M3         & 568M & \textbf{62.8} & \textbf{70.1} & 70.7 & \textbf{65.2} \\
Qwen3-Emb-0.6B & 596M & 58.3 & 66.1 & 70.4 & -- \\
\midrule
\multicolumn{6}{l}{\textit{References (278M)}} \\
mE5-base       & 278M & 60.1 & 67.6 & \textbf{71.7} & 55.9 \\
mE5-base distilled alone (control)$^\dagger$ & 278M & 59.5 & 66.0 & 71.0 & 55.4 \\
\midrule
\multicolumn{6}{l}{\textit{Our models (278M), three seeds, mean $\pm$ std}} \\
FT-E5 (Stage~I)          & 278M & 21.5$\pm$0.8 & 28.4$\pm$1.3 & 31.0$\pm$1.4 & 26.4$\pm$1.1 \\
ED-PlusLlama (Stage~III) & 278M & \underline{41.7}$\pm$0.2 & \underline{51.6}$\pm$0.4 & \underline{54.7}$\pm$0.7 & \underline{47.8}$\pm$0.5 \\
\midrule
\multicolumn{6}{l}{\textit{Single runs}} \\
ED-Llama+E5 (Stage~III)           & 278M & 39.2 & 50.2 & 52.5 & 43.6 \\
FT-E5, original checkpoint        & 278M & 33.0 & 42.1 & 45.3 & 39.3 \\
ED-PlusLlama, original run        & 278M & 45.3 & 55.2 & 58.9 & 51.3 \\
ED-PlusLlama, gentle teacher      & 278M & 47.3 & 57.4 & 61.0 & 53.2 \\
WiSE-FT, documented Stage~I, $\alpha$=0.25 & 278M & 58.8 & 66.6 & 70.4 & 60.5 \\
\bottomrule
\end{tabular}%
}
\vspace{3pt}
\caption{MLQARetrieval (nDCG@10$\times$100). Seed rows: three seed-trained models. Original rows: the original Stage~I checkpoint and the run built on it. mE5-base is
the non-adapted starting encoder, and $^\dagger$ marks a single run. AR, DE, EN: same-language queries and documents. Cross: mean of five cross-language pairs (ara-deu excluded, see text). \textbf{Bold}: best overall; \underline{underline}: best three-seed model.}
\label{tab:mlqa}
\end{table}

Stage~III improves over Stage~I by \textbf{+20.2 AR}, \textbf{+23.2 DE}, and
\textbf{+23.7 EN} nDCG@10 points (three-seed means), although none of our models
is trained on MLQA data. Against the stronger original Stage~I checkpoint, the
gains are smaller (+12.3, +13.1, and +13.6). The gain also appears across languages (the five pairs are ara-eng, deu-ara, deu-eng, eng-ara, and eng-deu in MTEB's naming): the cross-language average rises from 26.4 to 47.8. The Arabic--German
pair (ara-deu) scores near zero for every model (0.2 to 0.4, including BGE-M3),
which suggests a problem with that benchmark subset. We decided to exclude it
after seeing these scores, so the cross-language average covers five pairs.
Including it, the six-pair averages are 22.0 (Stage~I), 36.4 (ED-Llama+E5), 39.9
(ED-PlusLlama), 46.6 (mE5-base), and 54.4 (BGE-M3), which keeps the same ranking. The control that distills mE5-base alone stays within
about one point of the encoder itself (monolingual average 65.5 vs.\ 66.5), so the
gap of ED-PlusLlama comes from its fine-tuned teachers, not from the distillation step.
Stage~I contrastive fine-tuning degrades multilingual retrieval relative to the
non-adapted mE5-base (60.1, 67.6, and 71.7), and ensemble distillation in
Stage~III recovers part of that loss. A gap of about 17 points to mE5-base
remains on the monolingual average, and about 8 points across language pairs.
BGE-M3 leads on Arabic, German, and across languages with twice the parameters. The
gentle Stage~I teacher raises ED-PlusLlama by about 6 points in every language (single run), and
interpolating the documented Stage~I checkpoint with mE5-base at $\alpha=0.25$ (no training) comes within
1.3 points of mE5-base on the monolingual subsets and above it across language pairs (60.5 vs.\ 55.9), far above every distilled student. On
retrieval, adding the Stage~I teacher helps: ED-PlusLlama is above ED-Llama+E5 in every
column (cross-language 47.8 vs.\ 43.6, although ED-Llama+E5 is a single run), so the
small effect of Stage~I on Avg$_4$ does not carry over to retrieval. The training corpus is trilingual,
and most records pair a query with passages in other languages, so training
includes cross-language relevance pairs. It contains no MLQA data.

\subsection{Cost and Efficiency}

\begin{table}[!t]
\centering
\small
\setlength{\tabcolsep}{4pt}
\resizebox{\columnwidth}{!}{%
\begin{tabular}{lrrrr}
\toprule
\textbf{Model} & \textbf{Params} & \textbf{Texts/s} & \textbf{Latency (ms)} & \textbf{Memory (GiB)} \\
\midrule
ED-PlusLlama (ours)  & 278M & \textbf{1466} & \textbf{8.1} & \textbf{0.61} \\
mE5-base (not adapted) & 278M & \textbf{1468} & \textbf{8.0} & \textbf{0.61} \\
BGE-M3         & 568M &  769 & 14.3 &  1.16 \\
Qwen3-Emb-0.6B & 596M &  278 & 37.9 &  1.85 \\
Qwen3-Emb-4B   & 4.0B &   68 & 49.4 &  8.69 \\
E5-Mistral-7B  & 7.1B &   39 & 61.0 & 13.89 \\
\bottomrule
\end{tabular}%
}
\vspace{3pt}
\caption{Encoding cost. \textbf{Bold}: best (the two 278M models are tied within noise). One otherwise idle V100 (fp16, 128-token passages from our
corpus), median of three runs. Texts/s: batch size 32. Latency: median for batch
size 1. Memory: peak GPU memory at batch size 32.}
\label{tab:efficiency}
\end{table}

Table~\ref{tab:efficiency} compares encoding cost. Our student encodes 1.9 times faster than BGE-M3 with about half of its memory, and
it is 38 times faster than E5-Mistral-7B with about a twenty-third of the memory. It has the same cost as the non-adapted mE5-base, since both have the same architecture. 

The one-time cost is moderate. On one V100, Stage~I takes about 2 hours,
Stage~II about 13 hours for 127,161 steps, and the two Stage~III distillation runs
(ED-Llama+E5 and ED-PlusLlama) about 35 and 30 minutes, roughly 16 GPU-hours in
total. This excludes corpus construction (OCR, LLM rewriting and scoring, and
translation) and the teacher LLM scoring (about 0.9 million unique query--passage pairs per LLM for
Stage~II), which we did not time and which may dominate the cost.
Off-the-shelf models need no training. In our results, the training pays off only on
Banking77 and Tweet Sentiment. We did not compare against an embedding-plus-LLM-reranking pipeline or
compute a break-even point.

\section{Discussion and Limitations}
\label{sec:discussion}

\textbf{What drives the gain?} The reliable gain comes from ensemble distillation
with an LLM-preference teacher, not from a particular stage order. The two students
with such a teacher (ED-PlusLlama and ED-Llama+E5) beat every single fine-tuned model
(Table~\ref{tab:ladder}). The student without one (skip~II, 60.3) only ties the gentle
Stage~I recipe. With the documented Stage~I recipe, removing Stage~I costs 0.6 Avg$_4$ points, and in the matched Gemma4
comparison Stage~I and the base encoder are interchangeable as the second teacher (61.4
vs.\ 61.5, single runs). The configuration with the LLM-derived teacher scores 2.6 points higher than the one
without it (62.9 vs.\ 60.3); the teacher set and distillation history change together, so this
is not an isolated effect of the LLM. A control that distills the base encoder alone into a fresh student matches
the base encoder (Avg$_4$ 65.3 vs.\ 65.0, three seeds). Relative to this control, adding
teachers fine-tuned on our corpus lowers Avg$_4$ by 2.4 to 5.0 points and helps
consistently only on Banking77. The gains over Stage~I are therefore largely
consistent with recovering the base encoder. The matched comparison separates part of this: without
the raw base encoder as a teacher, the Gemma4 Stage~II model alone yields 57.0 instead of 61.5
(Table~\ref{tab:matched}, one run), so the base-encoder member plays an important role in the Gemma4 ensemble; we did not isolate it for ED-PlusLlama.

\textbf{When Stage~I degrades.} Contrastive fine-tuning on our corpus is a very
easy task: the training loss falls to about 0.004 within the first epoch. Each query is a rewrite of its source passage and the positives are language
versions of it, so the task is close to paraphrase or translation matching. False negatives between the two positives of a record cannot explain the drop (siblings share a batch for only about
0.02\% of pairs). With a
learning rate of $5\times10^{-5}$ for three epochs, the weights may drift without
a useful learning signal, and downstream scores fall. A gentler recipe degrades
them much less, and interpolating the weights with the base encoder at $\alpha=0.25$ removes most of the loss
(Table~\ref{tab:wise}), which suggests that the damage is a drift away from the
pre-trained solution and not a loss of capacity. We have not verified this mechanism. The embedding geometry does change strongly: the mean cosine between random passages
falls from 0.77 for the non-adapted encoder to about 0.01 after Stage~I and 0.06 for
ED-PlusLlama.  The shift alone does not explain the drop: the original and rerun Stage~I
checkpoints have the same mean cosine but differ by 5.7 Avg$_4$ points. On Banking77,
AmazonCF, and Tweet Sentiment, the gentle recipe stays within about two points of
mE5-base, while Reddit Clustering drops by about 21 points. Distilling together with the
base encoder recovers much of the drop (60.3 with Stage~I and the
base encoder, against 53.7 for Stage~I alone).

\textbf{Recipe or pipeline?} Two cheap changes recover most of the Stage~I damage. A
gentle Stage~I teacher lifts the full pipeline by 2.0 Avg$_4$ points (62.9 to 64.9), and
interpolating any of the three Stage~I checkpoints with the base encoder at
$\alpha=0.25$ matches the base encoder on Avg$_5$ (70.4 to 70.6 vs.\ 70.3) with no training. Interpolation is the
cheapest route: one Stage~I run, no LLM, no distillation.

\textbf{Multilingual transfer.} MLQARetrieval improves over Stage~I in Arabic,
German, English, and across language pairs, with no MLQA training data. Stage~I weakens the multilingual ability of the mE5-base backbone,
and Stage~III restores part of it, but not all. 

\textbf{Deployment.} The student is cheaper to serve than all four larger
baselines (Table~\ref{tab:efficiency}) and within about 2.5 points of BGE-M3 and E5-Mistral on Avg$_5$ (6 points below the Qwen3 models). It has the same cost as the non-adapted mE5-base, however, which scores higher on five of seven tasks and on
MLQARetrieval, so the student is preferable only on Banking77 and Tweet Sentiment. For retrieval, BGE-M3 is stronger.

\textbf{Limitations.} Several limitations remain.

\emph{Statistical evidence.} Stage~I, ED-PlusLlama, skip-Stage-II, the reversed order,
Stage~II alone with Gemma4, the gentle Stage~I recipe, and the distillation control use three seeds, and MLQARetrieval uses three seeds for
Stage~I and ED-PlusLlama. Stage~II alone with Llama, Stage~I followed by Stage~II,
ED-Llama+E5, LoRA, the five matched students, and the Stage~I interpolation rows are single runs, so differences of about one point or less among
them should not be over-read. The paired bootstrap covers test-set sampling only.
For the Stage~III seeds the Stage~II-derived teacher was fixed, so their stability does not cover
retrained Stage~II teachers.

\emph{Reproducibility of Stage~I.} The original Stage~I checkpoint scores higher than
three reruns of the documented recipe (Avg$_4$ 59.4 vs.\ 53.7). We could not find the
cause. The training-loss curves are indistinguishable. We therefore report both.

\emph{Ablation control.} Stage~I and Stage~II both start from the base encoder, so
order is tested only through two sequential runs and the matched comparison. The sequential runs use different LLM teachers (Llama for II$\to$I, Gemma4 for I$\to$II),
and rows~2 and 4 of the matched comparison differ in the Stage~I recipe. The reversed-order run uses
fewer records (301,231 pairs), batch size 32, and learning rate $2\times10^{-5}$ (Stage~I: all pairs, 64, $5\times10^{-5}$).

\emph{Tuning parity.} We tried only one gentle Stage~I recipe (learning rate $10^{-5}$,
one epoch) and ran no learning-rate sweep.

\emph{Benchmark-informed choice.} The weights of the ED-Llama+E5 teacher were
chosen by comparing three weightings on the classification tasks, with no
separate selection split. Results for ED-Llama+E5, and indirectly for
ED-PlusLlama, should therefore not be read as fully held-out. The same holds for the
interpolation weight: we evaluated three weights on the benchmarks reported, so the
best value ($\alpha=0.25$) is not selected on held-out data, and the interpolation
rows for the Stage~I checkpoints are single runs.

\emph{Evaluation scope.} We do not show finance-specific gains: on the English finance and legal classification tasks the adapted student does not exceed the starting encoder, and MLQARetrieval is general-domain. Headline is a Russian news task, not a financial one. Avg$_5$ and Avg$_4$ include general-domain tasks (AmazonCounterfactual and, for
Avg$_4$, Tweet Sentiment and Reddit Clustering). We have no finance-specific Arabic or German retrieval evaluation: all corpus records are used for training and no validation split is held out. We did not check the overlap between the
corpus and the evaluation sets.

\emph{Data availability.} The corpus is not publicly available. We have not audited the
licenses of the source documents, the Google Translate output, or the LLM outputs.

\emph{Benchmarks.} Our main external tasks are classification, plus a general QA retrieval benchmark (MLQARetrieval). We have no English-only fine-tuning control, no regularized or mixed-data fine-tuning, and no existing finance-specific embedder as a baseline.

\section{Conclusion}

We studied how domain-adapted and LLM-derived supervision combine in a compact
multilingual financial encoder. Distilling a domain-adapted teacher, an
LLM-preference teacher, and the base encoder into one 278M student is repeatable
across seeds (with the Stage~II-derived teacher fixed) and clearly beats
single-stage fine-tuning: about 9 points on a
four-task average against our documented Stage~I recipe, and 2.6 points against the best single fine-tuned model. Stage~I's value inside the ensemble depends on its recipe,
aggressive contrastive fine-tuning can degrade downstream scores under the
studied settings, and we found no robust effect of stage order. Two cheap changes
recover most of the loss: a gentle Stage~I teacher (Avg$_4$ 64.9 vs.\ 62.9, three
seeds) and training-free interpolation of the Stage~I weights with the base encoder,
which at weight 0.25 matches the base encoder on the five-task average
(70.4 to 70.6 vs.\ 70.3).

The student encodes 1.9 times faster than BGE-M3 with about half of its memory
and is within about 2.5 points of BGE-M3 and E5-Mistral on Avg$_5$, but BGE-M3 and the non-adapted base encoder remain stronger on retrieval, and the base encoder on five of seven tasks. A control that distills only the base encoder scores higher on Avg$_4$
than every student with a corpus-trained teacher. The student nevertheless improves multilingual retrieval over single-stage fine-tuning.

Future work should test
finance-specific retrieval benchmarks, add seeds for the single-run results, and
tune the interpolation weight and the Stage~I recipe on a held-out split.

\section*{Acknowledgment}
This research has been partially funded by the Lamarr Institute for Machine Learning and Artificial Intelligence, which is funded by the Federal Ministry of Research, Technology and Space (BMFTR) and the state of North Rhine-Westphalia.
\section*{AI Usage Disclosure}
Generative AI assisted with language editing and coding; all research decisions, results, and claims were verified by the authors.
\bibliographystyle{IEEEtran}
\bibliography{references}

\end{document}